\documentclass[10pt,twocolumn,letterpaper]{article}

\usepackage{wacv}      
\usepackage{algorithm}
\usepackage{algpseudocode}
\usepackage{adjustbox}
\usepackage{needspace}
\definecolor{wacvblue}{rgb}{0.21,0.49,0.74}
\usepackage[pagebackref,breaklinks,colorlinks,allcolors=wacvblue]{hyperref}

\def\wacvPaperID{12} 
\def\confName{WACV}
\def\confYear{2027}

\title{Sat360: Mask-Guided Text Alignment for Satellite Images}

\author{Brian Song$^{1}$ \qquad Aayush Dhakal$^{2}$ \qquad Nathan Jacobs$^{2}$\\
$^{1}$Brown University \qquad $^{2}$Washington University in St. Louis\\
{\tt\small brian\_song1@brown.edu, \{a.dhakal, jacobsn\}@wustl.edu}}

\begin{document}
\maketitle
\begin{abstract}
Understanding the relationship between satellite images and ground-level images is crucial for numerous geospatial applications, including autonomous navigation, urban planning, and search and rescue operations. Relevant works, such as GRAFT and Sat2Cap, have leveraged pre-trained vision-language models to learn the correspondence between satellite images and ground-level image descriptions. One key limitation of the existing approaches is that they learn a single ground-level representation for a given satellite image, resulting in coarse-grained information. In this work, we propose Sat360, a framework that learns how satellite images correspond to ground-level image descriptions for a given viewing direction. 
By matching directional crops from street-view panoramas to simple directional overhead masks, we learn fine-grained region alignment without manual labeling. We also study occlusion-aware masks as an exploratory visibility refinement and find that simple directional masks capture most of the benefit while requiring substantially less mask generation machinery. By leveraging the joint vision-language space, Sat360 enables zero-shot tasks such as fine-grained cross-view retrieval, orientation estimation, and open-vocabulary aerial segmentation. 

\end{abstract}

\begin{figure*}[ht]
  \centering
  \includegraphics[width=\linewidth]{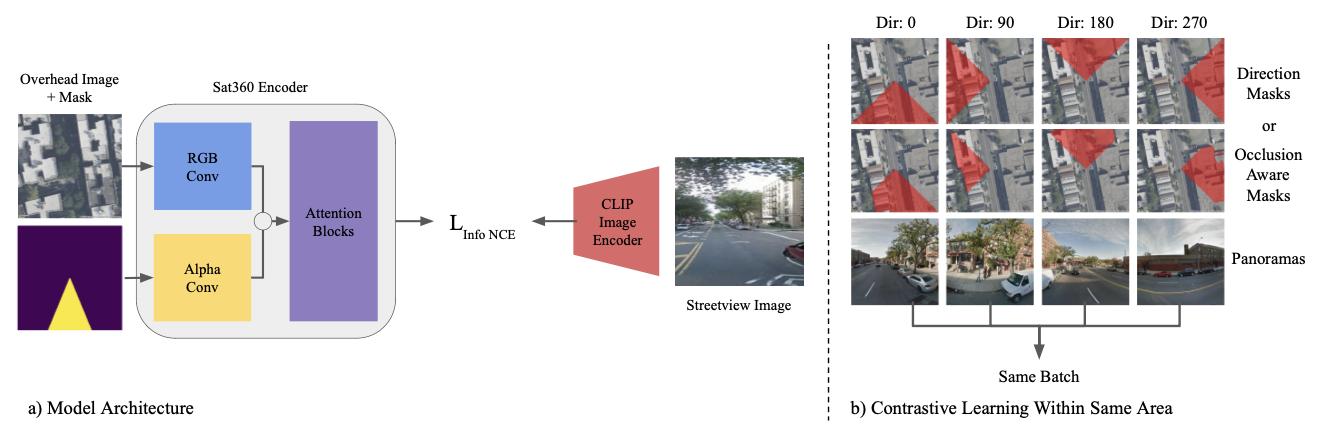}
  \caption{Overview of the Sat360 framework. 
\textbf{(a)} Model architecture: Sat360 uses a dual-encoder design. The street-view encoder is a frozen CLIP image encoder, while the overhead encoder follows the AlphaCLIP architecture and processes overhead images together with binary masks.
\textbf{(b)} Intra-location contrastive learning: For each geographic location, multiple directional panorama crops are paired with their aligned directional or occlusion-aware overhead masks and placed in the same batch. Matched panorama--mask pairs form positives, while other viewing directions from the same location provide hard local negatives.
}
  \label{fig:method}
\end{figure*}

\section{Introduction}
Understanding the relationship between overhead satellite imagery and street-level views is a fundamental challenge in computer vision and remote sensing. Each modality captures complementary information: overhead imagery provides a broad, bird's-eye view of spatial layout, while street-level imagery offers fine-grained, human-centric observations of buildings, streets, and objects. Bridging these perspectives supports a wide range of applications, including autonomous navigation \cite{Wang23,Shi22}, augmented reality \cite{Mithun23,Chiu18}, urban planning \cite{Lu20,Cao18,Li23}, disaster response \cite{Li24CVDisaster}, and environmental monitoring \cite{Barbierato20}. For example, a navigation system may need to localize a ground photo within satellite imagery to orient the user, while a disaster relief team may wish to connect ground-level observations of damaged structures with overhead context to plan access routes.
The emergence of large-scale vision-language models has opened new possibilities. Models such as CLIP~\cite{Radford21CLIP} and BLIP~\cite{Li22} have demonstrated the ability to learn joint embeddings of images and text, enabling open-vocabulary reasoning. Inspired by these developments, recent works such as GRAFT \cite{Mall24} and Sat2Cap \cite{Dhakal24} have introduced cross-view frameworks that connect satellite images with street-view images using CLIP embeddings. These approaches allow natural language queries over satellite imagery and support new forms of semantic interaction. Importantly, they establish that multimodal supervision linking imagery with text is a powerful way to bridge overhead and street-view perspectives.
However, existing cross-view vision-language model methods are constrained by how they represent spatial correspondence. Current approaches typically supervise a single global embedding for an overhead image paired with a ground-level description, which does not explicitly preserve which overhead region corresponds to each viewing direction. In reality, the relationship is inherently one-to-many: a single overhead patch can correspond to numerous ground-level observations depending on viewing position and orientation. For example, from the same intersection, one ground photo may capture a row of shops, while another captures a tree-lined street in the opposite direction. While either view may suggest a busy city, collapsing these diverse perspectives into a single global embedding erases crucial spatial detail.
This missing dimension, orientation, is particularly important for downstream tasks. Without explicit modeling of viewing direction, systems have difficulty reasoning about spatial layout, disambiguating perspectives that originate from the same location, or aligning ground-level descriptions to their correct position within overhead context. As a result, even though GRAFT and Sat2Cap introduced semantic grounding, they remain focused on coarse associations rather than fine-grained directional correspondence. Recent geometry-aware methods have incorporated explicit viewpoint constraints for cross-view synthesis tasks \cite{lin2025geometryguided, Qian_2023_ICCV} but do not learn orientation-aware vision-language representations.
In this work, we propose Sat360, a framework that addresses this limitation by explicitly incorporating orientation into cross-view vision-language alignment. Our key idea is to pair directional crops from street-view panoramas with simple directional masks in satellite imagery, enforcing alignment at both the location and direction level. Critically, we employ an intra-panorama contrastive objective that forces the model to distinguish between different directional views from the exact same physical location, moving beyond a simple positive/negative pairing. This mask-guided contrastive learning strategy produces orientation-aware embeddings without requiring manual annotations, while still benefiting from the semantic richness of pretrained vision-language models.
By modeling orientation directly, Sat360 bridges the gap between coarse one-to-one alignment and the inherently one-to-many structure of real-world cross-view correspondence. This enables richer, spatially grounded reasoning and opens the door to new capabilities such as zero-shot orientation estimation, fine-grained cross-view retrieval, open-vocabulary aerial segmentation, and captioning conditioned on both location and facing direction. Our contributions are as follows: 
\begin{itemize}[noitemsep, topsep=3pt, parsep=0pt, partopsep=0pt, leftmargin=15pt]
\item We introduce Sat360, a unified framework for location, orientation, and language alignment between street-view and satellite imagery.
\item We propose a simple directional mask-guided contrastive learning strategy for fine-grained cross-view correspondence without manual region annotations.
\item We analyze occlusion-aware masks as an optional visibility refinement and show that simple directional masks already capture most of the benefit.
\item We achieve strong zero-shot performance across multiple tasks, demonstrating Sat360's effective combination of geometric grounding and semantic understanding.
\end{itemize}

\section{Related Work}
\subsection{Vision-Language Models for Remote Sensing}
Vision-language models trained on large-scale image--text pairs have enabled natural language interaction with visual content, and their use in remote sensing has shown promising results. These models leverage joint embedding spaces to connect visual and textual modalities, enabling flexible querying of geospatial data. Early work applied vision-language models for tasks such as generating captions for overhead imagery \cite{Liu24, Hu23}, exploring how natural language descriptions could be automatically produced from satellite views. However, these methods often relied on curated datasets requiring costly human annotation \cite{Li24, Lu17, Yuan21}, limiting their scalability to diverse geographic regions. More recently, CLIP-based approaches \cite{Radford21CLIP} have been adapted to cross-view localization \cite{Dhakal24, Mall24}. These methods learn to align overhead imagery with ground-level street views in a shared embedding space, while preserving CLIP's ability to support natural language queries and zero-shot reasoning. Related remote-sensing grounding models localize text queries in overhead imagery using boxes or masks \cite{Zhou24GeoGround,Toker25SATGround}. However, existing cross-view VLM approaches typically treat alignment as a global correspondence problem, matching an overhead image with any street-view image taken at the same location. While effective for coarse localization, they do not capture fine-grained spatial correspondence or viewing orientation, which are critical for tasks requiring precise spatial reasoning. This gap motivates work on directional and orientation-aware alignment, where the goal is to connect specific regions of street-view panoramas with their corresponding overhead regions.

\subsection{Region Alignment}
Beyond general cross-view localization, several works incorporate orientation estimation, aligning directional crops of overhead imagery with corresponding street-view crops to reason about both location and viewing direction \cite{Sarlin23, Song23, Lentsch23, Rodrigues22}. Other geometry-aware cross-view methods use intermediate views, learned density fields, or explicit geometric conditioning for retrieval and synthesis \cite{Zeng22GroundSatellite,Qian_2023_ICCV,lin2025geometryguided}. These orientation-aware methods recognize that the relationship between overhead and ground views is fundamentally directional--the same geographic location can yield vastly different ground-level observations depending on which direction one is facing. While effective at establishing geometric correspondence, these approaches typically lack vision-language capabilities, limiting text-driven spatial reasoning or open-vocabulary tasks such as semantic segmentation with arbitrary text descriptions.
Vision-language methods have explored region-level alignment by focusing on specific parts of an image, either by cropping~\cite{Chen23,Zhong22} or by masking irrelevant regions~\cite{Liang23}. Cropping-based approaches extract relevant patches but discard contextual information from surrounding areas. Masking approaches preserve context while directing attention to regions of interest. AlphaCLIP \cite{Sun24} offers a simple alternative: adding a binary mask input to CLIP allows it to process the full image while attending to a specific region, avoiding the limitations of cropped inputs, which would remove valuable contextual information. This mask-conditioned approach preserves spatial context and relative positioning cues.
Building on these ideas, our model combines orientation-aware cross-view matching with mask-guided region supervision in CLIP embedding space, leveraging pretrained vision-language representations to learn fine-grained spatial correspondence while preserving natural language capabilities. By integrating directional alignment with region-level masking and vision-language understanding, we achieve a unified framework that supports both geometric precision and semantic flexibility.

\section{Method}
\label{sec:method}
\subsection{Sat360 Architecture}
As shown in \cref{fig:method}(a), our architecture follows a dual-encoder design consisting of separate street-view and overhead image encoders. The street-view encoder uses a frozen CLIP image encoder. Following GRAFT and Sat2Cap, we freeze the street-view encoder to preserve CLIP's strong generalization ability on natural street-view imagery. The overhead encoder is trainable and uses an AlphaCLIP-style mask-conditioned architecture initialized from CLIP, with a zero-initialized mask convolution. AlphaCLIP augments the standard vision transformer backbone by introducing a parallel convolutional pathway alongside the conventional RGB processing stream. Specifically, it extends the initial convolutional layer to accommodate an additional input channel dedicated to binary mask information. This architectural modification allows the encoder to simultaneously process both overhead imagery and corresponding visibility masks, enabling region-specific feature extraction while preserving the spatial context of the full image.

We employ the InfoNCE loss (Noise Contrastive Estimation)~\cite{Oord18} to maximize similarity between matched query-key pairs while minimizing similarity to negatives. Formally, for a set of $N$ queries, the loss is defined as:
\begin{equation}
\mathcal{L}_{\mathrm{InfoNCE}}
= -\frac{1}{N}\sum_{i=1}^{N}
\log\frac{\exp(\operatorname{sim}(q_i,k_i)/\tau)}
{\sum_{j=1}^{N}\exp(\operatorname{sim}(q_i,k_j)/\tau)}.
\label{eq:infonce}
\end{equation}
Here, $\text{sim}(\cdot, \cdot)$ denotes cosine similarity, $\tau$ is the temperature, and $N$ is the number of paired examples in the batch. Each query has one positive and $N-1$ negatives. Our key contribution is enforcing fine-grained, orientation-aware region alignment through intra-panorama contrastive learning. For each query $q_i$ (a street-view crop), we define its positive pair $k_i$ as the corresponding overhead view with a direction-conditioned mask (\cref{fig:method}(b)), explicitly linking the ground-level perspective to the relevant overhead region. Importantly, negatives $k_j$ ($j\ne i$) are sampled from two different sets: (1) global negatives from different geographic locations, and (2) local negatives from other directional views at the same location. This encourages the model to distinguish between semantically similar views corresponding to different spatial regions, enabling precise region-level localization.

\begin{figure}[ht]
  \centering
  \includegraphics[width=\linewidth]{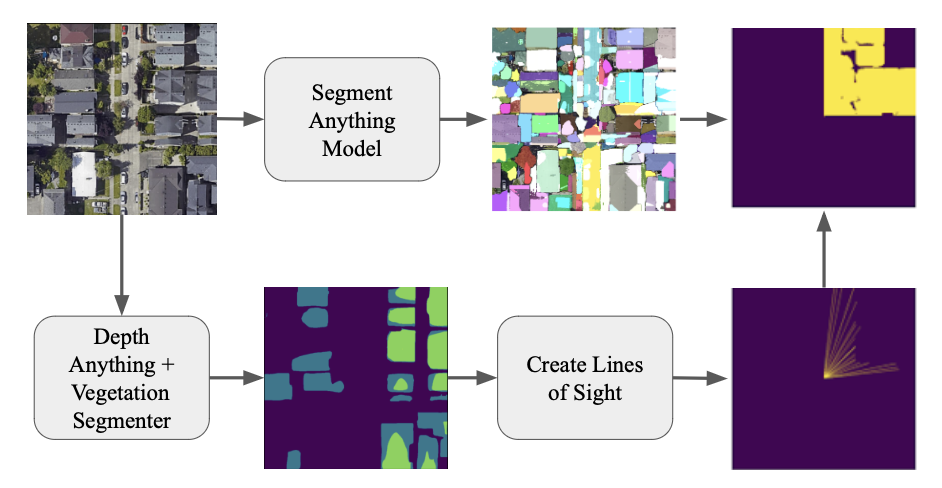}
  \caption{
    Optional occlusion-aware mask refinement. First, the Segment Anything Model (SAM) produces class-agnostic masks. Next, relative depth maps are estimated using the Depth Anything Model, while a vegetation segmentation model removes depth information from vegetated regions. Raycasting is then applied to compute lines of sight from the depth information. Finally, the lines of sight are combined with the masks to produce an approximate occlusion-aware mask.
  }
  \label{fig:generation}
\end{figure}

\subsection{Masks}
To establish cross-view region alignment, we generate overhead masks that correspond to a given street-view crop. Panoramas allow for arbitrary cropping, enabling us to flexibly vary both the viewing direction and the field of view (FOV). During training, we generate a set of non-overlapping directional crops and corresponding overhead masks for each location. This is achieved by dividing the $360^\circ$ panorama into discrete views based on the chosen FOV. We explore three mask configurations: a $90^\circ$ FOV sampled at $90^\circ$ intervals produces 4 views; a $45^\circ$ FOV sampled at $45^\circ$ intervals produces 8 views; and a $30^\circ$ FOV sampled at $30^\circ$ intervals produces 12 views. Each mask type and FOV configuration is trained as a separate model. During training, panorama heading/compass metadata is used to align street-view crops with north-up overhead masks. This multi-view strategy is applied consistently across both street-view crops and overhead masks, enforcing fine-grained, orientation-aware regional alignment.
We consider two types of masks for the overhead images:

\textbf{Direction Mask.}
The direction mask provides a straightforward correspondence between the street-view crop and the overhead image. We create a mask that extends outward from the center with the same direction and field of view as those of the street-view crop. Wider FOVs preserve more context, while narrower FOVs provide finer directional granularity. Although simple and useful for directional alignment, these masks do not account for occlusion. For example, a large building may block the view of smaller structures behind it, yet the direction mask would still include these occluded areas. 

\textbf{Occlusion-Aware Masks.}
The simple direction mask is our default mask because it is cheap, deterministic, and requires only viewing direction. We additionally study an occlusion-aware mask as an optional refinement to test whether approximate line-of-sight visibility provides extra signal beyond direction alone. This refinement is not required by the core Sat360 training objective; it is an alternative mask construction that leverages depth and semantic cues derived from overhead images, as shown in \cref{fig:generation}. At the core of this refinement is Depth Anything~\cite{Yang24}, a recent foundation model for monocular depth estimation. The model predicts a relative depth map of the overhead imagery. Although not metrically scaled, the relative height ordering of scene elements provides a useful cue for approximate occlusion reasoning. One important step is handling vegetation regions. Trees and shrubs frequently appear elevated in overhead imagery. However, from a street-level view, vegetation is rarely a reliable occlusion. In many cases, one can see through foliage, especially in sparse tree canopies, and this visibility varies with season (e.g., denser in summer and sparser in winter). This problem is amplified by the fact that the street-view and overhead images were not necessarily captured at the same time. To avoid introducing this inconsistency, we remove all vegetation entirely from the depth map. We obtain vegetation regions using an off-the-shelf MaskFormer segmentation model~\cite{Hersan23MaskFormer}.
The resulting masks are dilated to ensure full coverage before being zeroed out in the depth map. Next, we simulate line-of-sight visibility using a raycasting approach: rays are cast from the image center within the field of view, and at each step along a ray, pixels are marked visible if their depth slope does not indicate occlusion by nearer objects. When a ray intersects any segment produced by the Segment Anything Model (SAM)~\cite{Kirillov23}, a model that generates general-purpose, class-agnostic segmentation masks, we select the entire corresponding SAM mask. We then combine these selected SAM masks with the direction mask by retaining only the areas where they overlap. This produces a refined, occlusion-aware, class-agnostic mask that aims to better approximate the visible region from the street-view panorama without requiring manual labeling. Since errors in depth, semantic segmentation, or SAM can propagate into the final mask, we treat it as an approximate visibility cue rather than ground-truth visibility. The full procedure for visibility filtering using overhead images is summarized in Algorithm~\ref{alg:visibility-filtering}.
\begin{algorithm}
\caption{Visibility Filtering from Overhead Images}
\label{alg:visibility-filtering}
\begin{algorithmic}[1]
\For{each image pair $(P, O)$}
    \State Compute vegetation mask $V$ from $O$
    \State Estimate relative depth $D$ using Depth Anything
    \State Generate SAM masks $\mathcal{M}$ from $O$
    \State Set $D[V] = 0$
    \State Normalize and quantize: $D \gets \lfloor D/n \rfloor$
    \For{viewing angle $\theta$ in $[0^\circ, 360^\circ)$ with step $\Delta \theta$}
        \State Crop $P_\theta$ at direction $\theta$ with the chosen FOV
        \State $C \gets \textsc{Raycast}(D, \theta, \mathrm{FOV})$
        \State Select masks $\mathcal{M}_\text{vis} \subset \mathcal{M}$ overlapping $C$
        \State Generate FOV mask $F_\theta$ for direction $\theta$
        \State $M_\theta \gets F_\theta \cap \bigcup_{S\in\mathcal{M}_\text{vis}} S$
    \EndFor
\EndFor
\end{algorithmic}
\end{algorithm}

\section{Experiments and Results}
\label{sec:results}
\textbf{Datasets.}
We evaluate our approach on two complementary datasets that provide pairs of overhead images and street-view panoramas in diverse environments. The Brooklyn--Queens~\cite{Workman17} dataset contains over 160,000 image pairs covering suburban areas in New York. Each overhead image is centered at the location where the corresponding panorama was captured. To support high-quality mask generation, we re-downloaded overhead images using the Bing API to obtain higher-resolution versions than those originally provided. The VIGOR~\cite{Zhu21} dataset contains over 100,000 pairs covering urban areas in Manhattan, Chicago, San Francisco, and Seattle. For a given location, the dataset provides multiple overhead images with slightly different centers. We merge all overhead images from the same location into one. We train separate models for each dataset. 

\textbf{Baselines.}
We compare against several vision-language models. CLIP~\cite{Radford21CLIP} is the standard image--text pretraining model. AlphaCLIP allows mask inputs and tests whether mask conditioning alone is sufficient without cross-view training; we report directional masks for this baseline and vary both directional and occlusion-aware masks for Sat360. We treat directional masks as the practical default and use occlusion-aware masks to measure whether an additional visibility approximation adds useful signal. RemoteCLIP~\cite{Liu24} was trained to align overhead images with captions. We evaluate it in its released form without fine-tuning, as there is no natural source of captions for our datasets. GRAFT was trained to align an overhead image with a single street-view image, allowing us to better isolate the benefits of our orientation alignment. We further fine-tune it on each dataset for a fairer comparison.

\textbf{Implementation Details.}
All overhead images, masks, and street-view crops are resized to $224\times224$ before being fed into the models; optional occlusion-aware masks are generated from $512\times512$ overhead images before resizing. We vary mask type, field of view, and the number of views per location. Training and evaluation use dataset-specific partitions. Each Sat360 mask configuration is trained separately for five epochs with a maximum batch size of 240 on two NVIDIA GeForce RTX 4090 GPUs. The street-view encoder uses frozen CLIP weights, while the overhead encoder is initialized from CLIP with a zero-initialized mask convolution and trained with learning rates tuned between $10^{-4}$ and $10^{-6}$. Directional masks are generated analytically and can be cached, so their generation cost is negligible. Processing more views increases inference cost linearly with the number of masks considered, but each view uses the same $224\times224$ encoder input. Occlusion-aware masks are more expensive because they require offline GPU preprocessing with SAM, Depth Anything, vegetation segmentation, and raycasting.

\begin{table}[htbp]
  \centering
  \small
  \setlength{\tabcolsep}{4pt}
  \renewcommand{\arraystretch}{1.05}
  \begin{adjustbox}{max width=\linewidth}
    \begin{tabular}{lccccc}
      \toprule
      Model & Mask & FOV & R@1$\uparrow$ & R@10$\uparrow$ & R@20$\uparrow$ \\
      \midrule
      \multicolumn{6}{l}{\textbf{Brooklyn--Queens Dataset}} \\
      CLIP & None & -- & 1.1 & 5.5 & 8.8 \\
      RemoteCLIP & None & -- & 0.4 & 3.3 & 5.1 \\
      GRAFT & None & -- & 20.4 & 60.2 & 71.6 \\
      AlphaCLIP & dir & $90^\circ$ & 0.8 & 5.2 & 7.6 \\
      Sat360 & occ & $90^\circ$ & \textbf{25.9} & \textbf{71.8} & \textbf{82.7} \\
      \midrule
      \multicolumn{6}{l}{\textbf{Brooklyn--Queens Mask Configurations}} \\
      AlphaCLIP & dir & $45^\circ$ & 0.6 & 3.9 & 6.8 \\
      AlphaCLIP & dir & $30^\circ$ & 0.3 & 3.6 & 6.0 \\
      Sat360 & dir & $90^\circ$ & 21.2 & 65.3 & 79.0 \\
      Sat360 & occ & $45^\circ$ & \textbf{29.3} & \textbf{71.8} & \textbf{83.2} \\
      Sat360 & dir & $45^\circ$ & 28.1 & 71.2 & 83.2 \\
      Sat360 & dir & $30^\circ$ & 25.4 & 67.5 & 79.3 \\
      \midrule
      \multicolumn{6}{l}{\textbf{VIGOR Dataset}} \\
      CLIP & None & -- & 0.6 & 5.3 & 9.3 \\
      RemoteCLIP & None & -- & 0.5 & 2.3 & 5.3 \\
      GRAFT & None & -- & \textbf{20.2} & 59.8 & 74.2 \\
      AlphaCLIP & dir & $90^\circ$ & 0.2 & 6.7 & 11.5 \\
      Sat360 & occ & $90^\circ$ & 19.2 & \textbf{65.5} & \textbf{78.0} \\
      \midrule
      \multicolumn{6}{l}{\textbf{VIGOR Mask Configurations}} \\
      AlphaCLIP & dir & $45^\circ$ & 0.3 & 4.9 & 10.1 \\
      AlphaCLIP & dir & $30^\circ$ & 0.4 & 4.1 & 7.0 \\
      Sat360 & dir & $90^\circ$ & 18.9 & 62.5 & 78.1 \\
      Sat360 & occ & $45^\circ$ & \textbf{22.7} & \textbf{66.0} & \textbf{79.8} \\
      Sat360 & dir & $45^\circ$ & 20.8 & 65.8 & 78.4 \\
      Sat360 & dir & $30^\circ$ & 15.7 & 55.7 & 71.4 \\
      \bottomrule
    \end{tabular}
  \end{adjustbox}
  \caption{Cross-view image retrieval performance on the Brooklyn--Queens and VIGOR datasets. ``None'' indicates no masking applied; ``dir'' and ``occ'' indicate directional and occlusion-aware masks, respectively, at the specified field-of-view (FOV) angle.}
  \label{tab:cross_area_retrieval}
\end{table}

\textbf{Cross-View Image Retrieval.}
The task is to retrieve the correct street-view panorama crop given an overhead input. For each overhead location, we generate masks for different viewing angles. Sat360 and AlphaCLIP operate directly on masked overheads. By contrast, CLIP, RemoteCLIP, and GRAFT do not natively support masked inputs, so we use the full overhead image for retrieval. We sample 1,000 test overhead locations and construct masked overheads and corresponding panorama crops for each viewpoint. Retrieval is performed over the entire gallery, using cosine similarity between overhead and panorama embeddings. We report Recall@K. As shown in \cref{tab:cross_area_retrieval}, Sat360 outperforms most baselines. While GRAFT performs better than the other baselines,
Sat360's specialized masking and training provide a more robust mechanism for learning these precise relationships. Occlusion-aware masks perform best in retrieval, but simple directional masks remain close, especially at a $45^\circ$ FOV, where the two masking strategies become more similar. This suggests that most of the gain comes from direction-conditioned alignment, while the occlusion-aware refinement provides a smaller task-dependent improvement. Among the different mask view configurations, $45^\circ$ FOV masks achieve the best retrieval performance, although later results show that segmentation benefits from finer directional masks.

\begin{table}[htbp]
\centering
\small
\setlength{\tabcolsep}{4pt}
\renewcommand{\arraystretch}{1.05}
\begin{adjustbox}{max width=\columnwidth,center}
\begin{tabular}{lccccc}
\toprule
Model & Mask & FOV & Acc@$1^\circ$ & Acc@$10^\circ$ & Acc@$20^\circ$ \\
\midrule
\multicolumn{6}{l}{\textbf{Brooklyn--Queens Dataset}} \\
CLIP & zero-out & $90^\circ$ & 0.1 & 6.3 & 11.3 \\
RemoteCLIP & zero-out & $90^\circ$ & 1.5 & 8.0 & 14.3 \\
GRAFT & zero-out & $90^\circ$ & 2.3 & 10.6 & 19.6 \\
AlphaCLIP & dir & $90^\circ$ & 1.8 & 7.3 & 12.9 \\
Sat360 & occ & $90^\circ$ & \textbf{13.3} & \textbf{32.3} & \textbf{45.1} \\
\midrule
\multicolumn{6}{l}{\textbf{Brooklyn--Queens Mask Configurations}} \\
RemoteCLIP & zero-out & $45^\circ$ & 1.3 & 7.9 & 15.5 \\
RemoteCLIP & zero-out & $30^\circ$ & 1.3 & 7.1 & 15.4 \\
GRAFT & zero-out & $45^\circ$ & 2.3 & 10.3 & 17.5 \\
GRAFT & zero-out & $30^\circ$ & 2.2 & 8.9 & 14.1 \\
AlphaCLIP & dir & $45^\circ$ & 2.0 & 8.6 & 16.6 \\
AlphaCLIP & dir & $30^\circ$ & 2.0 & 9.1 & 16.4 \\
Sat360 & dir & $90^\circ$ & 7.9 & 26.5 & 41.8 \\
Sat360 & occ & $45^\circ$ & \textbf{23.2} & \textbf{40.8} & \textbf{49.9} \\
Sat360 & dir & $45^\circ$ & 20.8 & 40.1 & 48.0 \\
Sat360 & dir & $30^\circ$ & 21.8 & 31.5 & 47.5 \\
\midrule
\multicolumn{6}{l}{\textbf{VIGOR Dataset}} \\
CLIP & zero-out & $90^\circ$ & 5.9 & 10.9 & 14.8 \\
RemoteCLIP & zero-out & $90^\circ$ & 2.0 & 8.8 & 14.9 \\
GRAFT & zero-out & $90^\circ$ & \textbf{9.9} & 20.5 & 30.3 \\
AlphaCLIP & dir & $90^\circ$ & 0.4 & 6.7 & 11.3 \\
Sat360 & dir & $90^\circ$ & 7.5 & \textbf{30.3} & \textbf{44.2} \\
\midrule
\multicolumn{6}{l}{\textbf{VIGOR Mask Configurations}} \\
RemoteCLIP & zero-out & $45^\circ$ & 1.0 & 7.8 & 12.8 \\
RemoteCLIP & zero-out & $30^\circ$ & 1.7 & 7.0 & 13.2 \\
GRAFT & zero-out & $45^\circ$ & 7.5 & 17.8 & 26.0 \\
GRAFT & zero-out & $30^\circ$ & 2.4 & 14.6 & 22.2 \\
AlphaCLIP & dir & $45^\circ$ & 1.2 & 9.4 & 17.0 \\
AlphaCLIP & dir & $30^\circ$ & 1.7 & 7.3 & 15.5 \\
Sat360 & occ & $90^\circ$ & 8.5 & 26.3 & 41.6 \\
Sat360 & occ & $45^\circ$ & \textbf{13.7} & 35.4 & 45.5 \\
Sat360 & dir & $45^\circ$ & 10.5 & \textbf{36.7} & \textbf{52.5} \\
Sat360 & dir & $30^\circ$ & 11.7 & 35.1 & 47.9 \\
\bottomrule
\end{tabular}
\end{adjustbox}
\caption{Orientation accuracy (\%) within $1^\circ$, $10^\circ$, and $20^\circ$ of the reference angle. ``Zero-out'' sets pixels outside the directional wedge to zero; ``dir'' and ``occ'' are directional and occlusion-aware mask inputs. FOV specifies the wedge width. Higher values are better.}
\label{tab:orientation}
\end{table}

\textbf{Orientation.} 
We further evaluate orientation prediction using 72 masks corresponding to unique viewing directions at $5^\circ$ intervals ($360^\circ$ coverage). This configuration, far exceeding the maximum of 12 views per image seen during training, provides a fair and challenging evaluation of each model's orientation prediction.
The street-view panorama crops are encoded and compared against the masked overhead encoding. The mask with the highest similarity is the predicted orientation. Performance is reported as angular accuracy (Acc@$K^\circ$), i.e., the percentage of predictions whose circular angular error is at most $K^\circ$.
To adapt CLIP, RemoteCLIP, and GRAFT for orientation prediction, we evaluate two variants. First, we apply a zero-out mask that sets all pixels outside the direction mask to zero.
Second, we try a polar transform~\cite{Shi20}, where we warp the overhead image into polar coordinates so that a crop corresponds directly to a specific orientation. Since zero-out masking worked best, we report those results. AlphaCLIP and Sat360 use overhead masks corresponding to different orientations directly. As shown in \cref{tab:orientation}, results follow a trend similar to that of the cross-view retrieval results, with Sat360 outperforming the baselines in most comparisons and the best mask-view configuration using a $45^\circ$ FOV. However, on VIGOR, direction masks perform better than occlusion-aware masks, possibly because large, regularly oriented buildings provide a strong alignment cue. In Brooklyn--Queens, irregular occlusions such as trees and small houses may instead favor occlusion-aware masking. Overall, the small gap between directional and occlusion-aware masks indicates that simple directional masks are already a strong and efficient choice, with the optional refinement helping mainly in settings where visibility cues are more reliable.

\begin{figure*}[!t]
  \centering
  \includegraphics[width=0.82\textwidth]{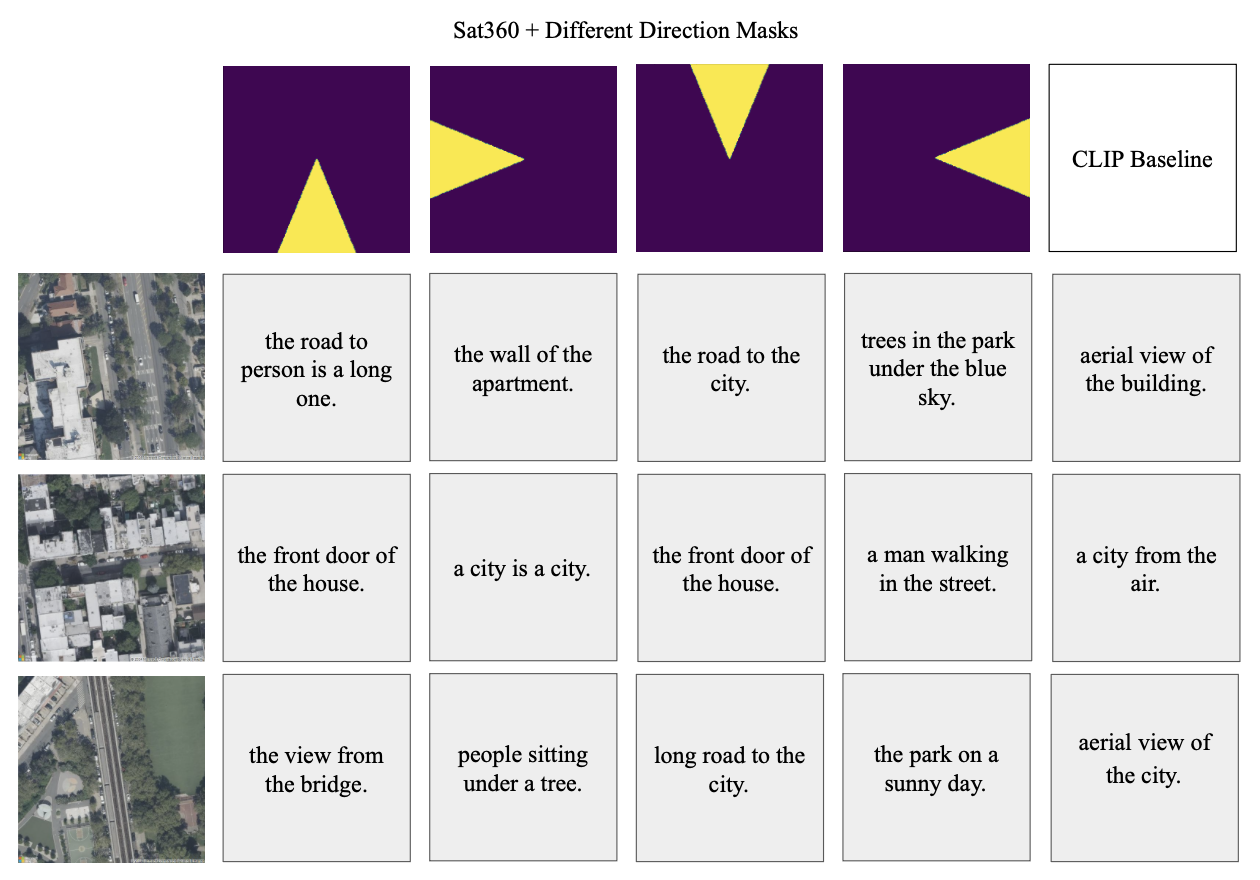}
  \vspace{-4pt}
  \caption{Comparison of generated captions using the original CLIP encoder versus our Sat360 encoder across different masked regions. Rows show examples from overhead imagery with masks applied in different orientations. CLIP tends to produce generic captions such as ``aerial view of the building'' and ``a city from the air.'' In contrast, Sat360 generates more detailed and contextually accurate descriptions. For example, in row 2, captions for directions pointing toward the houses both say ``the front door of the house,'' while other directions omit references to houses. Additionally, in row 3, Sat360 correctly identifies the regions with a bridge and park.}
  \label{fig:captions}
\end{figure*}
\textbf{Segmentation.} 
We evaluate segmentation performance on the Brooklyn--Queens dataset, which provides ground-truth masks, for four classes: roads, sidewalks, buildings, and tree canopy. This tests whether the learned mask-conditioned embedding transfers to open-vocabulary region labeling, rather than replacing a fully supervised segmentation model. To perform segmentation, we use the CLIP text encoder to embed each class label and compare these embeddings with model outputs for different aerial image and mask combinations. For each image, we generate dense SAM masks, input the overhead image with each mask into the model, and assign each mask to the class with the highest similarity to the extracted features. We measure performance by using intersection over union (IoU). The results for various model configurations are summarized in \cref{tab:segmentation}. The best directional-mask model outperforms the occlusion-aware models, even though the latter performed better in some cross-view retrieval and orientation settings. This suggests that segmentation benefits from complete spatial coverage to label subregions accurately. The $30^\circ$ directional setting provides finer spatial granularity, explaining why it is strongest for this region-labeling task even though $45^\circ$ is a better default for retrieval and orientation. Interestingly, although AlphaCLIP was trained on a curated dataset of SAM masks paired with text labels similar to our evaluation setup, Sat360 with 12 views and $30^\circ$ FOV direction masks achieves 41.0 IoU compared with 39.9 for AlphaCLIP. This highlights the strength of our image-to-image approach, which requires no text supervision yet captures richer spatial detail for segmentation.

\begin{figure}[!t]
  \centering
  \includegraphics[width=\linewidth]{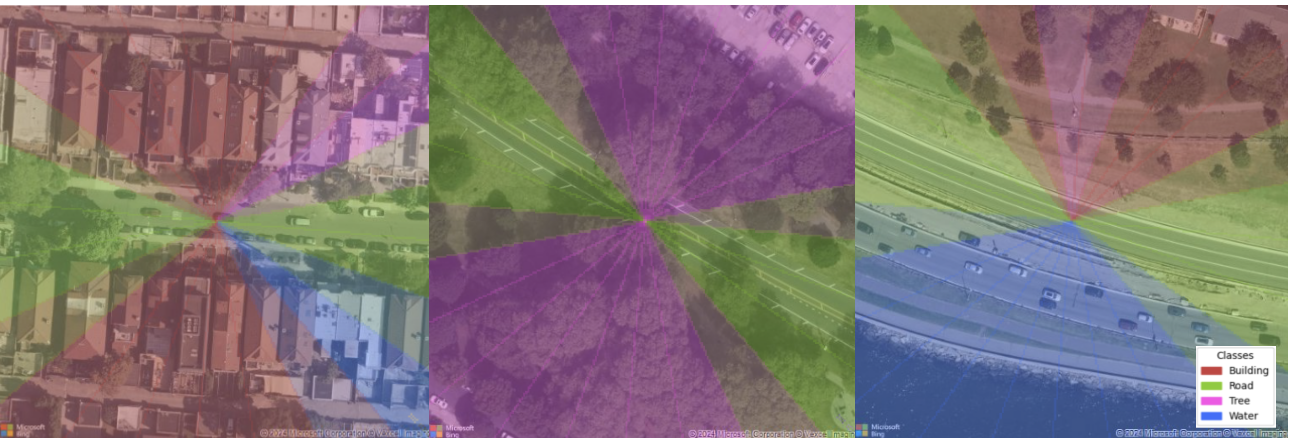}
  \vspace{-4pt}

  \caption{Region labeling results across multiple orientations for four classes: Building, Road, Tree, and Water. 
Sat360 assigns class labels by comparing mask embeddings with text embeddings. Some classes, such as road, carry more influence. For example, in the second image, certain regions labeled as road contain more tree pixels than road pixels. In the third image, water was selected as the most representative class.}
  \label{fig:semantic}
\end{figure}

\textbf{Qualitative Results: Captioning.}
Our model's training in CLIP space makes it compatible with other techniques that utilize CLIP. We demonstrate this by integrating our Sat360 encoder into the ClipCap~\cite{mokady2021clipcap} captioning model. By replacing the original CLIP encoder with the Sat360 encoder, we can generate captions for specific regions of overhead images without additional training or fine-tuning. \cref{fig:captions} compares captions produced by CLIP and Sat360 with direction masks across different masked regions. This qualitative comparison illustrates region-conditioned embeddings rather than a controlled captioning benchmark. While CLIP tends to produce generic descriptions summarizing the entire scene, Sat360 generates more region-specific captions that reflect the content of each masked area.

\begin{table}[htbp]
  \centering
  {\small{
  \begin{tabular}{@{}lc@{}}
    \toprule
    Model & IoU (\%) \\
    \midrule
    AlphaCLIP & 39.9 \\
    Sat360 + $90^\circ$ dir & 36.9 \\
    Sat360 + $90^\circ$ occ & 29.6 \\
    Sat360 + $45^\circ$ dir & 31.4 \\
    Sat360 + $45^\circ$ occ & 33.3 \\
    Sat360 + $30^\circ$ dir & \textbf{41.0} \\
    \bottomrule
  \end{tabular}
  }}
  \caption{Segmentation IoU (\%) on Brooklyn--Queens for different models and mask configurations.}
  \label{tab:segmentation}
\end{table}

\begin{figure*}[!t]
  \centering
  \includegraphics[width=0.82\linewidth]{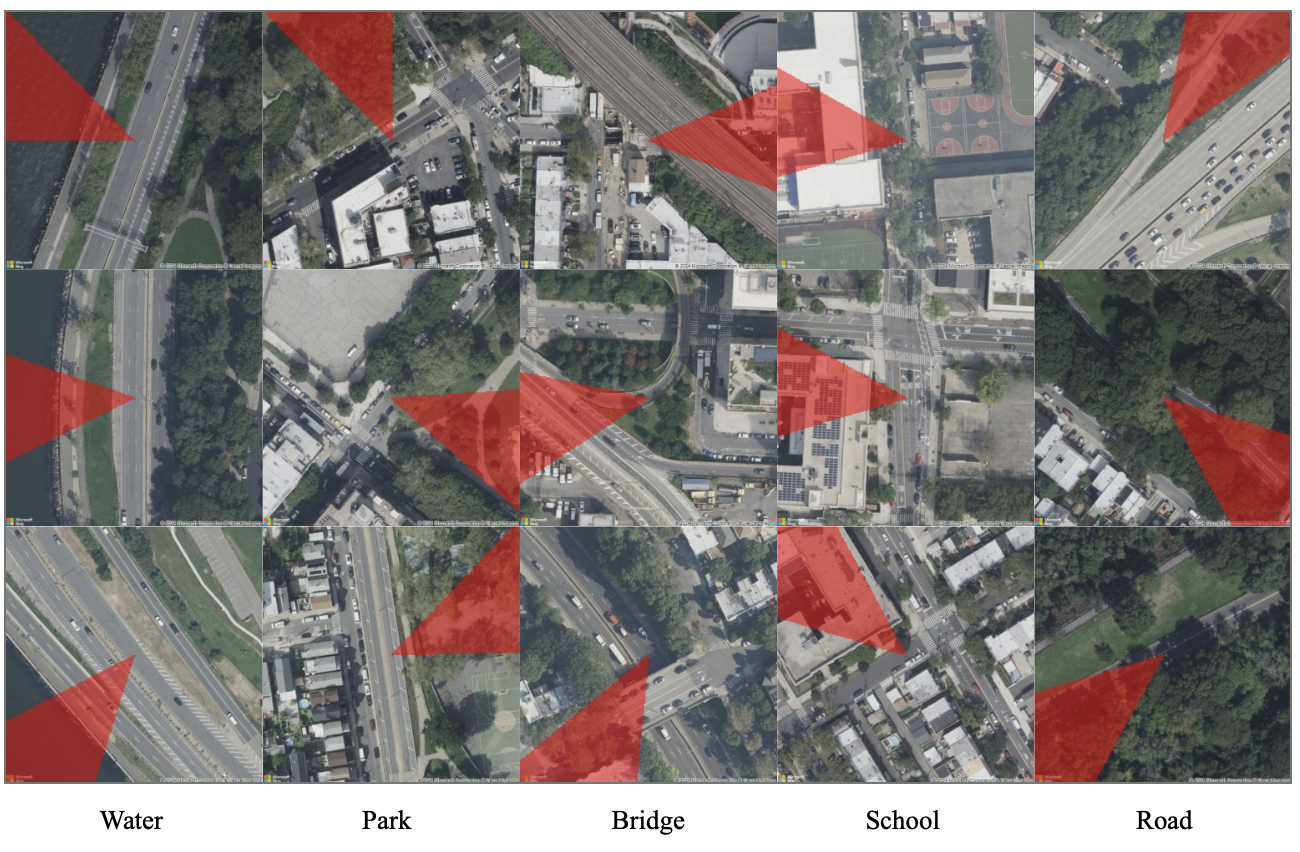}
  \vspace{-4pt}

  \caption{Top three text-to-image-mask retrieval results using Sat360. From left to right, each column corresponds to a different query: Water, Park, Bridge, School, and Road. The masks point toward the correct class. For example, masks for water point toward water and those for road point along the road direction.}
  \label{fig:retrieval}
\end{figure*}

\textbf{Qualitative Results: Region Labeling.}
To further analyze how Sat360 represents different regions, we evaluate its performance on region labeling within the same image. While captioning demonstrates how different regions can be described in natural language, labeling focuses on how well the model distinguishes between predefined categories (e.g., building vs. water). In \cref{fig:semantic}, we present results for four classes: Building, Road, Tree, and Water. This qualitative vocabulary differs from the quantitative segmentation classes. Overhead images with directional mask embeddings for different orientations are matched against text embeddings of the target classes. Since each directional mask can include multiple semantic regions, this task is inherently ambiguous when a wedge contains several object classes. The results show that Sat360 generally makes the correct matches and changes its prediction as the mask rotates across different parts of the same overhead image. We also observe that Sat360 places a strong emphasis on the presence of water and roads. Even when these features appear at the boundaries of a direction-mask query, the model tends to associate the region more strongly with them than other classes. 

\textbf{Qualitative Results: Text-Based Retrieval.} 
The previous experiments, captioning and region labeling, demonstrated that Sat360 can distinguish between different regions within the same image. We now turn to a broader setting: text-based retrieval across different images. \cref{fig:retrieval} shows qualitative examples of retrieval results. Given a text query such as Water, Park, Bridge, School, or Road, we embed the query and compare it against Sat360 embeddings of candidate image-mask pairs. This evaluates whether the learned direction-conditioned representation can support open-vocabulary search beyond the image where the query was formed. We display the top three retrieval results for each text query. The retrieved masks consistently highlight regions that align well with the intended semantics. For example, Water queries reliably return regions that point directly toward the center of water bodies. Park returns regions that are filled with trees and walkways, and Bridge returns regions pointed at bridges. Notably, Road returns regions that follow the orientation of the road network, demonstrating Sat360's sensitivity to spatial direction as well as content.

\section{Conclusion}
We presented Sat360, a framework for fine-grained alignment between street-view panoramas and overhead satellite imagery through mask-guided contrastive learning. By explicitly incorporating directional correspondence, Sat360 moves beyond coarse global alignment and captures the one-to-many relationship between overhead and street-level perspectives. Our evaluation shows that simple directional masks already provide strong retrieval, orientation, and segmentation performance, while optional occlusion-aware masks offer modest gains in some matching settings. This suggests that the main benefit comes from direction-conditioned alignment and that simple directional masks are a practical default. Training in CLIP space also enables zero-shot language capabilities with spatial awareness. The current approach still relies on heading metadata and is evaluated on urban and suburban datasets, leaving broader geographic settings for future work.

\clearpage
{
    \small
    \bibliographystyle{ieeenat_fullname}
    \bibliography{main}
}

\end{document}